\pdfoutput=1
\documentclass[preprint]{preprint}
\usepackage{colortbl}
\usepackage{tabularx}
\newcolumntype{Y}{>{\centering\arraybackslash}X}
\IfFileExists{stfloats.sty}{\usepackage{stfloats}}{}
\graphicspath{{figures/}{./}}

\titleformat{\subsection}[hang]
  {\linespread{1}\normalfont\fontsize{10pt}{12pt}\selectfont}
  {\thesubsection}{1ex}{}
\titleformat{\subsubsection}[hang]
  {\linespread{1}\normalfont\fontsize{9pt}{11pt}\selectfont}
  {\thesubsubsection}{1em}{}

\definecolor{fcstblsub}{RGB}{231,238,247}
\definecolor{fcstblalt}{RGB}{245,248,252}
\newcommand{\FCSTH}[1]{\textcolor{white}{#1}}
\newcommand{\RCTwoRowHeaderBot}[1]{\raisebox{6.5pt}[0pt][0pt]{\textcolor{white}{#1}}}

\newcommand{\RCTableStyle}{%
  \footnotesize\setlength{\tabcolsep}{3.5pt}\renewcommand{\arraystretch}{1.20}%
  \setlength{\aboverulesep}{0pt}\setlength{\belowrulesep}{0pt}%
  \arrayrulecolor{fcsblue}}

\newsavebox{\rcfitbox}
\newcommand{\RCFitWidth}[2]{%
  \sbox{\rcfitbox}{#2}%
  \ifdim\wd\rcfitbox>#1\resizebox{#1}{!}{\usebox{\rcfitbox}}\else\usebox{\rcfitbox}\fi}

\newcommand{\RCFigureW}[5][!t]{%
  \begin{figure*}[#1]\centering
  \includegraphics[width=#4\textwidth]{#3.pdf}%
  \caption{#5}\label{fig:#2}%
  \end{figure*}}

\title{Local Background Fitting for Reference-Based Localization of Generative Image Edits}

\author[1]{Hailong~Wang}
\author[1,+]{Wuzheng~Tan}
\author[1]{Bing~Han}
\author[1]{Zixin~Zhang}
\author[2]{Jian~Weng}
\author[1]{Ru~Meng}

\address[1]{College of Cyber Security, Jinan University, Guangzhou 511443, China}
\address[2]{School of Cyberspace Security, Guangzhou University, Guangzhou 510006, China}

\corremail{tanwuzheng@jnu.edu.cn}

\begin{abstract}
Generative image editing can alter textures and colors outside the intended edit region. These changes make it difficult to localize an edit even when the original image is available. We propose ReferenceContrast, which uses the archived reference to estimate the background component of the observed differences. After aligning the image pair and reducing the blur mismatch between the images, the method fits reference-derived responses for reconstruction, smoothing, and residual displacement over a neighborhood around each location. A shared two-pass readout uses the remaining differences together with the original image-pair features to refine the edit mask. Across 600 test sources, ReferenceContrast achieved the highest intersection over union (IoU) among the evaluated methods on unperturbed full editor outputs in each of three domains, averaging 89.27\% at a threshold of 0.5. With frozen calibrated thresholds, it achieved 95.26\% IoU on the original CoCoGlide pairs and 87.82\% on MagicBrush. Under local reference warping and query blur followed by JPEG compression, it improved full-output IoU over the matched same-input control by 2.90 and 2.74 percentage points, respectively, using the frozen calibrated thresholds. The corresponding gains on 120 independent sources were 2.93 and 3.34 points.
\end{abstract}

\begin{document}

\section{Introduction}
\label{sec:introduction}

Content provenance registries, newsroom archives, and digital asset management systems can retain an original image alongside redistributed copies~\cite{black2021comparator,black2022simprov}. When a suspect image can be linked to its archived original, reference-assisted manipulation localization seeks to identify the region that was edited~\cite{qu2024caaa}. In conventional copy--move and splicing workflows, pixels outside the manipulated region usually remain largely intact. Once the images are aligned, their differences can therefore provide a useful cue for localization.

Generative editing makes this comparison less reliable. Latent diffusion editors can alter textures and colors outside the intended edit region when they reconstruct the full image~\cite{rombach2022ldm,brooks2023instructpix2pix,ricker2024aeroblade}. Subsequent blurring, recompression, or geometric distortion can introduce further differences. As a result, a detector that responds to every visible difference may flag unedited regions, while simply reducing its sensitivity can obscure small edits.

A related problem arises in astronomical difference imaging, where residual registration errors can produce strong responses near sharp intensity gradients~\cite{zackay2016subtraction}. This observation motivates us to ask which differences can be explained by the reference image itself. Reconstructing or smoothing the reference reveals how its textures respond to re-encoding and blur. Spatial derivatives of its features describe how those features change under small displacements~\cite{baker2004lucaskanade,simard1991tangentprop}. Together, these responses provide a basis for estimating background changes near a candidate edit.

This observation motivates \emph{ReferenceContrast}. The method first corrects geometric and blur mismatches using affine registration, spectral blur matching, and gated nonrigid alignment~\cite{rueckert1999ffd}. It then extracts features using a frozen DINOv3 ConvNeXt-Small encoder~\cite{simeoni2025dinov3}. The first readout pass estimates which locations are likely to belong to the background. At each location, we fit the reference-derived responses to the surrounding differences, excluding the center from the fit, and use the fitted coefficients to estimate the background difference at the center. A second pass through the same readout combines the gradient-normalized residual with the original image-pair features to refine the edit mask.

To examine the effect of background changes, we compare each full editor output (FR) with a matched local splice (SP) that preserves the edited foreground and restores the reference pixels outside the target mask. We evaluate ReferenceContrast against seven publicly released localization and change-detection methods, a control trained with the same inputs and protocol, and a DASS model equipped with the same reference correction. We make three contributions.

\begin{itemize}
\item We introduce ReferenceContrast for reference-based localization of generative image edits. It combines geometric and blur correction with a shared two-pass readout that refines an initial edit mask using background-compensated residuals and the original image-pair features.

\item Inspired by astronomical difference imaging, we develop a local background fit that uses reconstruction, smoothing, and displacement responses derived from the archived reference. Fitting these responses outside the center reduces the influence of the candidate edit on the background estimate. Gradient-aware normalization then accounts for the greater sensitivity of residuals near strong edges.

\item We use paired full editor outputs and local splices to measure the effect of restoring the reference background while keeping the edited foreground fixed. We also evaluate zero-shot transfer on two public benchmarks and test whether the gains over the matched control persist on independent sources.
\end{itemize}
\section{Related work}
\label{sec:related-work}

\subsection{Image manipulation localization and reference comparison}
Most image manipulation localization methods operate in a blind, query-only setting, searching a single suspect image for statistical inconsistencies, noise-pattern anomalies, or boundary artifacts~\cite{chen2021mvss,guillaro2023trufor,yu2024diffforensics,bazyleva2025xedit}. While effective on traditional splicing and copy--move forgeries, query-only detectors face severe ambiguity when latent diffusion editors synthesize locally realistic content or when recompression attenuates weak forensic traces. Proactive schemes address this gap by embedding fragile or hybrid watermarks prior to image release~\cite{zhang2025omniguard,yang2025stableguard}, but they cannot protect legacy archives or unmarked originals.

In provenance-driven settings where an unmarked source image can be retrieved~\cite{black2021comparator,black2022simprov}, constrained or reference-assisted localization compares the received image directly against its archived counterpart. Qu et al.~\cite{qu2024caaa} introduced DASS, a difference-aware semantic segmentation model that takes an image pair and its difference map to localize manipulations; recent work such as UGD-IML~\cite{mi2026ugdiml} extends diffusion-based localization across constrained and unconstrained settings, while CrossNeXt~\cite{liu2026crossnext} pairs Siamese ConvNeXt features with edge-aware recalibration for conventional image splicing.

Under generative editing, however, full-image reconstruction alters unedited background pixels well outside the intended target~\cite{rombach2022ldm,brooks2023instructpix2pix}. Prior studies have shown that autoencoder reconstruction errors carry strong forensic cues~\cite{ricker2024aeroblade} and that pairwise edit relations help disentangle manipulation artifacts~\cite{zhu2026pal}. To account for generative drift or semantic intent, Zhuang et al.~\cite{zhuang2026sigma} incorporate zero-edit VAE reconstructions for training-stage calibration and ground semantic differences with editing instructions, while Baraldi et al.~\cite{baraldi2025what} use multimodal large language models to evaluate instruction-guided changes. ReferenceContrast complements these directions by measuring how the current archived reference responds to reconstruction, smoothing, and small shifts, and fitting those responses at inference to estimate and subtract the local background component of the observed difference.

\subsection{Alignment, background modeling, and change detection}
Comparing two versions of the same scene under geometric mismatch has deep roots in classical registration and invariance modeling. Lucas--Kanade alignment relates spatial image gradients to local parametric displacement~\cite{baker2004lucaskanade}, free-form deformations extend registration to smooth nonrigid warps~\cite{rueckert1999ffd}, and Tangent Prop formalizes local transformation invariances through directional derivatives~\cite{simard1991tangentprop}. In astronomical image subtraction, Zackay et al.~\cite{zackay2016subtraction} further showed that residual positional uncertainty induces gradient-dependent variance along sharp edges, motivating variance-normalized difference statistics.

In parallel, modern scene change detection exploits dense visual backbones such as ConvNeXt and DINOv3~\cite{liu2022convnext,simeoni2025dinov3} to compare image pairs without task-specific retraining~\cite{zheng2024anychange} or under viewpoint and alignment shifts~\cite{lin2025rscd,kim2025gescf,yeh2026fastgescf,liu2026geoscd}. Although these detectors handle coarse geometric discrepancies, they are designed to highlight semantic object changes rather than separate localized generative edits from global autoencoder drift and post-processing blur. ReferenceContrast combines explicit geometric and blur correction with a local regression that accounts for residual sub-pixel displacement alongside appearance responses measured on the same archived source.

\subsection{Generative editing benchmarks}
Recent benchmarks for generative editing evaluate spatial and textual alignment~\cite{wang2023editbench}, semantic significance~\cite{chen2025csi}, instruction-guided multi-turn edits~\cite{zhang2023magicbrush}, diffusion-based inpainting~\cite{guillaro2023trufor}, and realistic sequential manipulations~\cite{zhu2026rita}. Because most public benchmarks provide only the final edited image, it is difficult to measure the isolated effect of background reconstruction on localization while holding the edited foreground pixels fixed. In addition to zero-shot testing on CoCoGlide and MagicBrush, our controlled evaluation pairs full editor outputs with background-restored local splices sharing the identical edited foreground, allowing us to isolate the impact of background variation.

\section{Method}
\label{sec:method}

\begin{figure*}[t]\centering
\includegraphics[width=\textwidth]{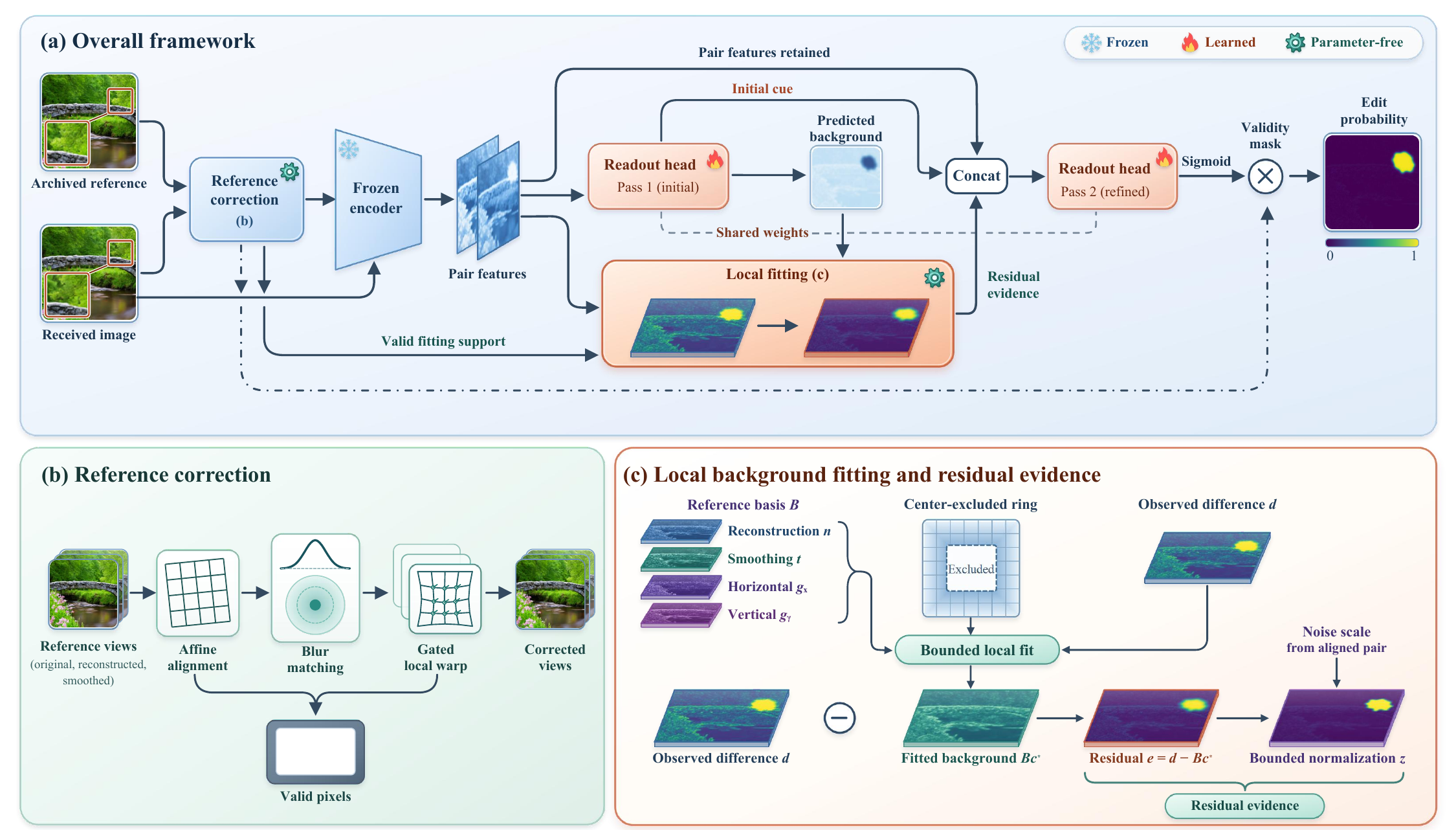}
\caption{Overview of ReferenceContrast. After multi-stage reference correction, a shared readout produces an initial edit probability map whose complement weights a ring-shaped background neighborhood around each location. A bounded local regression fits the coefficients of four reference-derived responses for reconstruction, smoothing, and sub-pixel displacement within that ring, and a second pass through the same readout combines the noise-normalized residual with the original image-pair features. Reference views and response fields are shown schematically.}\label{fig:framework}
\end{figure*}

\subsection{Problem formulation and overview}
Given an archived, unmarked reference image $r\in[0,1]^{3\times H\times W}$ and a received query image $y$ derived from the same source, reference-based edit localization aims to predict a pixel-wise probability map $P\in[0,1]^{H\times W}$ indicating the intended edited region. We assume that the archived source identity is known (for example, via provenance lookup), that the query and reference depict the same underlying scene, and that any geometric misalignment between them lies within the capture range of our registration stage.

As illustrated in Fig.~\ref{fig:framework}, ReferenceContrast addresses background drift and residual misalignment through three coupled stages. First, we generate two deterministic reference views (an autoencoder reconstruction and a Gaussian-smoothed copy) and align all three reference views to the query via affine registration, radial blur matching, and a gated local warp (Section~\ref{sec:method-correction}). Second, we extract frozen early-stage visual features to construct a four-direction local response basis capturing reconstruction, smoothing, and first-order spatial displacement (Section~\ref{sec:method-basis}). Third, a weight-sharing two-pass convolutional readout uses the initial edit probabilities to downweight likely edited cells during local background fitting, solves a box-constrained local regression over a surrounding ring to compensate for explainable background changes, normalizes the remaining residual against an edge-aware noise floor, and refines the final mask by fusing the residual evidence with the original image-pair representation (Sections~\ref{sec:method-fitting} and~\ref{sec:method-readout}).

\subsection{Multi-stage reference correction}
\label{sec:method-correction}
Before geometric alignment, we construct two fixed transformations directly from the archived reference $r$: a deterministic variational autoencoder reconstruction $\mathcal V(r)$, obtained by decoding the posterior mean, and a Gaussian-smoothed image $\mathcal G(r)$, filtered with a separable $9\times9$ kernel of standard deviation $1.2$. Forming $\mathcal V(r)$ and $\mathcal G(r)$ prior to warping ensures that all three views are resampled onto the same query grid.

To align the reference to the query without any ground-truth mask or known warp, a shared feature encoder $E_\theta$ extracts dense descriptors from $y$ and $r$. We first initialize translation by minimizing a trimmed mean of channel-normalized feature differences over a bounded search window, and then refine a global affine mapping $T_{\widehat\vartheta}$ using the local linearization of Lucas--Kanade registration~\cite{baker2004lucaskanade}. Specifically, six robust Gauss--Newton updates on the feature grid followed by twelve updates on locally averaged pixel colors yield the affine transform mapping query coordinates to reference sampling coordinates. Applying the same bilinear resampling operator $\mathcal W$ to all three archived views gives
\begin{equation}
 \bar r=\mathcal W(r,T_{\widehat\vartheta}),\quad
 \bar v=\mathcal W(\mathcal V(r),T_{\widehat\vartheta}),\quad
 \bar b=\mathcal W(\mathcal G(r),T_{\widehat\vartheta}).
\end{equation}
Registration runs an extra feature pass on the reference and remains fixed during segmentation training so that gradients from the localization loss do not destabilize alignment.

Because redistributed images often undergo low-pass filtering or recompression, we next compensate for global blur mismatch. Using pixels weighted by a robust function of their initial query--reference difference, we estimate a radial transfer function from the query--reference cross-spectrum across 24 frequency rings. The resulting Wiener gain estimate is shrunk toward unity, clipped to $[0,1.05]$ to limit amplification, and applied uniformly to $\bar r$, $\bar v$, and $\bar b$.

Finally, to handle mild nonrigid distortions that an affine transform cannot capture, we fit a coarse-to-fine $8\times8$ free-form deformation (FFD) control grid~\cite{rueckert1999ffd} sequentially at $1/8$, $1/4$, and $1/2$ spatial resolution. Levenberg--Marquardt updates are accepted only when they strictly decrease a robust Huber objective. To prevent unnecessary warping on already aligned pairs, the deformation field is gated and interpolated to the full input grid only if it reduces the background alignment loss by more than 4\% and exhibits a root-mean-square displacement of at least 0.6 pixels. Throughout the remainder of this section, $\bar r$, $\bar v$, and $\bar b$ denote the fully corrected reference views. From the composed warp, we track two distinct validity masks: a pixel-center \emph{fitting support} used during local regression and an image-boundary \emph{output validity mask} $\eta_{\mathrm{px}}$ applied to the final prediction.

\subsection{Reference-derived response basis}
\label{sec:method-basis}
Rather than relying on raw pixel subtraction, which is highly sensitive to local luminance and color shifts, we operate in the frozen stem and first stage of DINOv3 ConvNeXt-Small~\cite{simeoni2025dinov3} ($D=96$ channels, spatial stride $s=4$). Let $q,a,v,b$ denote the resulting feature maps for $y,\bar r,\bar v,\bar b$, respectively, and let $\nu(z)=\sqrt{D}\,z/\max(\lVert z\rVert_2,\epsilon)$ denote per-location channel normalization. The observed query--reference difference $d$, together with the source-specific reconstruction response $n$ and smoothing response $t$, is defined as
\begin{equation}
 d=\nu(q)-\nu(a),\quad n=\nu(v)-\nu(a),\quad
 t=\nu(b)-\nu(a).
\end{equation}
Because autoencoder re-encoding and blurring affect textured foliage, flat skies, and sharp edges differently, evaluating $n$ and $t$ on the archived image itself supplies local directions tailored to the exact content of each scene.

Even after affine and local registration, small sub-pixel alignment errors can persist along strong edges. Motivated by first-order transformation invariance~\cite{simard1991tangentprop}, we augment the appearance responses with horizontal and vertical spatial derivatives of the normalized reference features $\widetilde a=\nu(a)$:
\begin{equation}
 \begin{aligned}
 g_x(i)&=\frac{\widetilde a(i+\mathbf e_x)-\widetilde a(i-\mathbf e_x)}{2s},\\
 g_y(i)&=\frac{\widetilde a(i+\mathbf e_y)-\widetilde a(i-\mathbf e_y)}{2s},
 \end{aligned}
\end{equation}
where dividing by the feature stride $s$ scales $g_x$ and $g_y$ to unit image-pixel displacement. Stacking the four vectors at each feature cell $j$ forms the local response basis $B_j=[n_j,t_j,g_{x,j},g_{y,j}]\in\mathbb R^{D\times4}$, enabling the subsequent regression to explain correlated appearance and geometric residuals jointly.

\subsection{Local background fitting}
\label{sec:method-fitting}
To separate unedited background from candidate edits before estimating local background parameters, we first construct an image-pair representation $\Phi$ concatenating the normalized query and reference features, their signed and absolute differences, log feature amplitudes, amplitude differences, and spatially rearranged query and reference pixels (packing each $4\times4$ pixel block directly into channels without interpolation). A shared convolutional readout $h_\phi$ performs an initial pass with zero-filled residual channels:
\begin{equation}
 \ell^{(0)}=h_\phi([\Phi,0]),\qquad P^{(0)}=\sigma(\ell^{(0)}),
\end{equation}
where $\sigma(\cdot)$ is the sigmoid function. From this initial edit probability map, we compute background support weights on the stride-4 feature grid as
\begin{equation}
 w_j=\operatorname{sg}\!\left[(1-\mathcal A_4(P^{(0)})_j)^2\right]\eta_j,
\end{equation}
where $\mathcal A_4$ denotes $4\times4$ average pooling, $\operatorname{sg}(\cdot)$ stops gradient propagation, and $\eta_j$ is the pooled fitting support within cell $j$. Gradients are stopped through the support weights and the local fit. The first-pass probability map is supervised directly.

At each feature cell $i$, we estimate local background coefficients over a square annular ring $\Omega_i$ with outer radius 16 and inner radius 4 feature cells, so the coefficients used at $i$ are estimated strictly from cells outside the central window via the bounded ridge regression problem
\begin{equation}
 \begin{split}
 c_i^*=\arg\min_{c\in\mathcal B}\;&
 \sum_{j\in\Omega_i}w_j\lVert d_j-B_jc\rVert_2^2
 +(\lambda m_i+\epsilon)\lVert c\rVert_2^2,\\
 m_i={}&\sum_{j\in\Omega_i}w_j,
 \end{split}
\end{equation}
where $c=(\alpha,\beta,\gamma_x,\gamma_y)^\top$ weights reconstruction, smoothing, and horizontal and vertical displacement, respectively, with $\lambda=10^{-4}$, $\epsilon=10^{-6}$, and the feasible box
\begin{equation}
 \mathcal B=[0,1.5]\times[0,3]\times[-2,2]\times[-2,2].
\end{equation}
The nonnegativity constraints on $\alpha$ and $\beta$ restrict appearance compensation to physically plausible forward directions of reconstruction and blur, whereas $\gamma_x$ and $\gamma_y$ remain signed to accommodate bidirectional sub-pixel shifts. Whenever the local weighted support $m_i$ falls below 8 (for example, inside a very large edit), we fall back to image-wide background support outside the same central exclusion, and set $c_i^*$ to zero if global support is also insufficient.

Expanding the quadratic objective yields $4\times4$ normal-equation sufficient statistics at every cell:
\begin{equation}
 \begin{aligned}
 G_i&=\sum_{j\in\Omega_i}w_jB_j^\top B_j+
       (\lambda m_i+\epsilon)I_4,\\
 u_i&=\sum_{j\in\Omega_i}w_jB_j^\top d_j,
 \end{aligned}
\end{equation}
which can be accumulated efficiently across the spatial grid via box pooling. Because $\lambda m_i+\epsilon>0$, each $G_i$ is strictly positive definite and the box-constrained problem admits a unique global minimizer. We solve each bounded problem from the unconstrained solution via projected coordinate updates to identify a candidate active face, solve the reduced linear system, verify the Karush--Kuhn--Tucker (KKT) conditions, and fall back to exhaustive 81-face enumeration only when needed. Holding the solved coefficients detached during training and subtracting the fitted background component from the observed feature difference yields the compensated residual
\begin{equation}
 e_i=d_i-\alpha_in_i-\beta_it_i-
             \gamma_{x,i}g_{x,i}-\gamma_{y,i}g_{y,i}.
\end{equation}
Although $e_i$ suppresses differences explained by surrounding reference responses, its raw magnitude alone is not a sufficient decision statistic because residual sensitivity varies strongly with local image contrast.

\subsection{Gradient-aware residual normalization and shared readout}
\label{sec:method-readout}
Even after linear displacement compensation, raw feature residuals $e_i$ are not directly comparable across different spatial regions of an image. In smooth areas such as sky or walls, unmodeled noise remains small, whereas along sharp object boundaries any slight residual registration error produces disproportionately large feature discrepancies. In astronomical difference imaging, small registration errors contribute more variance near sharp intensity gradients~\cite{zackay2016subtraction}, and we apply the same principle to normalize feature residuals near strong image edges. We estimate the noise statistics from valid pixels after excluding large residuals, then group the remaining pixels by reference-gradient energy. Computing the variance within each stratum via its median absolute deviation yields a spatially uniform background variance $\sigma_{\mathrm{bg}}^2$ and a local gradient-dependent positional variance $\sigma_{\mathrm{pos},i}^2$ derived from the variance slope and local gradient energy. To form a bounded evidence channel suitable for convolutional readout, we standardize the compensated residual as
\begin{equation}
 z_i=\tanh\!\left(\frac{e_i}{
 3\sqrt{\max(\sigma_{\mathrm{bg}}^2,0.02^2)+\sigma_{\mathrm{pos},i}^2}}\right),
\end{equation}
where the $0.02^2$ variance floor keeps the denominator well-conditioned on nearly identical image pairs and the hyperbolic tangent saturates extreme outliers.

In the second pass, we assemble the compensation evidence bundle $\Xi$ by concatenating $e$, $|e|$, the four basis fields, the fitted coefficient map $c^*$, the selected support fraction, the pooled first-pass logit, and the normalized residual $z$. At the same time, we retain the original image-pair representation $\Phi$ alongside $\Xi$ and pass $[\Phi,\Xi]$ through the same shared convolutional readout $h_\phi$, producing refined logits $\ell^{(1)}=h_\phi([\Phi,\Xi])$ and the final localization map
\begin{equation}
 P=\eta_{\mathrm{px}}\odot\sigma(\ell^{(1)}),
\end{equation}
where $\eta_{\mathrm{px}}$ is the pixel-level output validity mask. Preserving $\Phi$ in the second pass ensures that direct comparison cues remain accessible whenever a genuine edit partially lies within the fitted response span. Sharing parameters across both passes (covering the pointwise projection, dilated depthwise residual blocks, and subpixel output projection) keeps the online model compact while all reference views, corrections, and local fits are executed by fixed, deterministic operators.

\section{Experiments}
\label{sec:experiments}

\subsection{Experimental setup}
\subsubsection{Datasets and editing protocols}
To evaluate localization across both natural photographs and synthetic imagery, we construct a controlled benchmark of 2,160 source images split evenly among COCO~\cite{lin2014coco}, Open Images~\cite{kuznetsova2020openimages}, and synthetic scenes generated with Stable Diffusion 2.1~\cite{rombach2022ldm}. These sources are partitioned into disjoint training, calibration, development, and test sets of 1,200, 120, 240, and 600 images, respectively. We kept images from the same prompt family in the same split. Each source contributes three distinct target masks spanning nominal area ratios of 3\%, 8\%, 18\%, and 35\%, covering compact, irregular, and holed or multi-component shapes.

For every source image $r$ and target mask $M$, Stable Diffusion 2 inpainting (\texttt{stable-diffusion-2-inpainting}) produces a full-output regeneration $y_{\mathrm{FR}}$ (FR), where the entire image passes through the latent autoencoder and denoising pipeline. To isolate the impact of background drift from foreground synthesis, we also form a matched local splice (SP), $y_{\mathrm{SP}}=M\odot y_{\mathrm{FR}}+(1-M)\odot r$, which preserves the exact edited foreground inside $M$ while restoring the original reference pixels outside $M$. The native test split thus comprises 1,800 edited targets evaluated as both FR and SP pairs at $512\times512$ resolution.

To assess robustness under imperfect alignment, post-processing, and unseen editors, we construct perturbation and transfer panels on a balanced 120-source test subset (360 targets). Reference translations span 0.5 to 4 pixels, while affine perturbations combine translations up to 8 pixels, rotations within $\pm2^\circ$, and scale factors in $[0.96,1.04]$. Smooth nonrigid misalignment is simulated via a $4\times4$ interpolated displacement grid bounded by 2.5 pixels per coordinate, and post-processing degrades the query with a $13\times13$ Gaussian blur ($\sigma=2$) followed by JPEG compression at quality 75. For cross-editor transfer, the same 120 sources and targets are re-edited using Stable Diffusion 1.5 and SDXL~\cite{rombach2022ldm,podell2024sdxl}. We further evaluate unmasked instruction-guided editing with InstructPix2Pix~\cite{brooks2023instructpix2pix} on 120 additional COCO sources, using object-level annotations withheld from both the editor and all localization models as intended target masks.

\subsubsection{Implementation details and baselines}
  \begin{table*}[!tb]\centering\RCTableStyle
  \caption{Native localization (\%, 200 sources per domain). Continuous scores use a threshold of 0.5. Best in bold, second best underlined.}\label{tab:native}%
  \RCFitWidth{\textwidth}{\begin{tabularx}{\textwidth}{l*{10}{Y}}
\toprule
\rowcolor{fcsblue}
 & \multicolumn{2}{c}{\FCSTH{COCO IoU$\uparrow$}} & \multicolumn{2}{c}{\FCSTH{Generated IoU$\uparrow$}} & \multicolumn{2}{c}{\FCSTH{Open Images IoU$\uparrow$}} & \multicolumn{2}{c}{\FCSTH{Overall IoU$\uparrow$}} & \multicolumn{2}{c}{\FCSTH{Overall FPR$\downarrow$}} \\
\arrayrulecolor{white}\cline{2-11}\arrayrulecolor{fcsblue}
\rowcolor{fcsblue}
\RCTwoRowHeaderBot{Method} & \FCSTH{FR} & \FCSTH{SP} & \FCSTH{FR} & \FCSTH{SP} & \FCSTH{FR} & \FCSTH{SP} & \FCSTH{FR} & \FCSTH{SP} & \FCSTH{FR} & \FCSTH{SP} \\
\rowcolor{fcstblsub}
\multicolumn{11}{c}{\emph{Released models}} \\
DASS (released) & 45.49 & 57.17 & 47.18 & 57.46 & 47.13 & 58.10 & 46.60 & 57.58 & 0.62 & \underline{0.14} \\
\rowcolor{fcstblalt}
SIGMA & 59.88 & 77.22 & 67.78 & 75.56 & 59.72 & 76.06 & 62.46 & 76.28 & 3.68 & 0.80 \\
Segment Any Change & 17.52 & 19.05 & 12.35 & 13.30 & 15.28 & 17.94 & 15.05 & 16.76 & \textbf{0.42} & 0.29 \\
\rowcolor{fcstblalt}
RSCD & 13.70 & 13.65 & 5.33 & 5.39 & 13.25 & 13.30 & 10.76 & 10.78 & 7.19 & 6.91 \\
GeSCF & 28.70 & 33.62 & 26.06 & 27.92 & 25.72 & 33.05 & 26.83 & 31.53 & 1.30 & 2.08 \\
\rowcolor{fcstblalt}
FastGeSCF & 11.66 & 11.01 & 4.76 & 4.41 & 11.81 & 11.84 & 9.41 & 9.09 & 4.93 & 3.99 \\
GeoSCD & 31.15 & 31.94 & 31.94 & 30.87 & 29.38 & 32.86 & 30.82 & 31.89 & 6.94 & 20.92 \\
\rowcolor{fcstblsub}
\multicolumn{11}{c}{\emph{Models trained under the common protocol}} \\
Same-input control & 86.81 & \underline{97.54} & \underline{89.22} & \underline{97.35} & 85.91 & \underline{97.18} & 87.31 & \underline{97.36} & \underline{0.52} & 0.16 \\
\rowcolor{fcstblalt}
Aligned DASS & \underline{87.34} & \textbf{97.97} & 88.46 & \textbf{97.91} & \underline{87.05} & \textbf{97.75} & \underline{87.62} & \textbf{97.88} & 0.65 & \textbf{0.11} \\
Ours & \textbf{89.62} & \underline{97.54} & \textbf{89.97} & 97.33 & \textbf{88.22} & 97.17 & \textbf{89.27} & 97.34 & 0.60 & 0.18 \\
\bottomrule
\end{tabularx}
}%
  \end{table*}
We initialize ReferenceContrast and the same-input control from the same four-direction background-fitting reader and fine-tune each for 1,536 AdamW updates~\cite{loshchilov2019adamw} with the encoder frozen, using a learning rate of $10^{-5}$, weight decay of $0.01$, and gradient-norm clipping at 5. Each update uses two source groups, each comprising a full editor output, its matched local splice, and an unedited query. Across these groups, native inputs, translations, affine warps, local warps, and blur followed by JPEG compression account for approximately 30\%, 10\%, 20\%, 20\%, and 20\% of the training schedule, respectively. Both readout passes are jointly supervised with pixel-wise, region-overlap, and boundary losses.

We train two matched comparators under the same data, reference correction, and fine-tuning budget. To isolate the incremental value of explicit background compensation, \emph{Same-input control} uses the identical backbone, reference correction, response directions, initialization, training schedule, and parameter count, but feeds the uncompensated difference $d$ with zeroed fitting and normalization channels into its second pass. To compare against an independent architecture sharing the same reference correction, \emph{Aligned DASS} equips the DASS model~\cite{qu2024caaa} with our correction module, output validity mask, and the same fine-tuning budget from its own starting weights. We also benchmark seven publicly released localization and change-detection models: released DASS~\cite{qu2024caaa}, SIGMA~\cite{zhuang2026sigma} (run in image-pair mode without text instructions), Segment Any Change~\cite{zheng2024anychange}, RSCD~\cite{lin2025rscd}, GeSCF~\cite{kim2025gescf}, FastGeSCF~\cite{yeh2026fastgescf}, and GeoSCD~\cite{liu2026geoscd}. Throughout the tables and figures, \emph{Ours} denotes ReferenceContrast.

\subsubsection{Metrics and statistical analysis}
We measure performance across the full output grid (with out-of-bounds locations masked out in the prediction while metrics are still aggregated over the entire grid) using intersection over union (IoU), background false-positive rate (FPR, the percentage of unedited pixels flagged as edited), and pixel-level average precision (AP), all reported as percentages. On controlled benchmarks, scores are first averaged within each source and then macro-averaged equally across the three domains. For fixed-threshold evaluation, continuous probability maps are thresholded at 0.5 while models releasing binary masks retain their native decisions. For calibrated comparisons, each model's decision threshold is selected on the 120-source calibration split to target a nominal 1\% FR background FPR and held fixed for all subsequent tests; whereas ReferenceContrast, the same-input control, and Aligned DASS weight calibration sources equally, SIGMA pools background pixels across calibration images. We estimate pointwise 95\% confidence intervals using 5,000 paired bootstrap resamples clustered by source (or by prompt family for synthetic images) and by COCO source identity on public benchmarks.

\subsection{Comparison with existing methods}
\subsubsection{Native localization across three image domains}
\RCFigureW[!t]{methods}{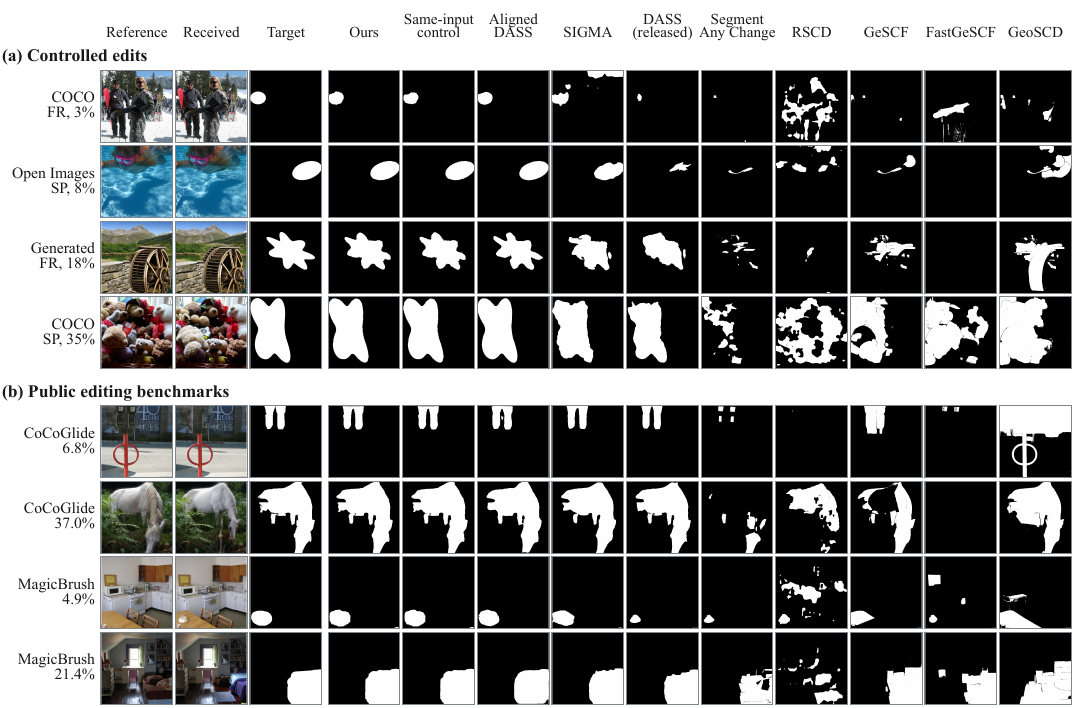}{0.86}{Qualitative comparison of the ten methods in Table~\ref{tab:native} (threshold 0.5 for continuous outputs; released binary decisions otherwise). Target areas are nominal in (a) and measured from the public ground-truth masks in (b). Panel (b) shows four examples from the public benchmarks. Table~\ref{tab:public} reports aggregate results for the four models evaluated on the full public benchmarks.}
Table~\ref{tab:native} summarizes localization performance across all three native domains at the fixed 0.5 threshold. ReferenceContrast achieves the highest FR IoU in every domain (89.62\% on COCO, 89.97\% on Generated, and 88.22\% on Open Images), yielding an overall FR IoU of 89.27\%. This surpasses Aligned DASS (87.62\%), the matched Same-input control (87.31\%), and SIGMA (62.46\%, the strongest released baseline), while general-purpose scene change detectors (Segment Any Change, RSCD, GeSCF, FastGeSCF, and GeoSCD) remain below 31\% FR IoU.

Restoring the reference background narrows the differences among the three trained models: ReferenceContrast (97.34\%) and Same-input control (97.36\%) both exceed 97\% IoU on SP, while Aligned DASS reaches 97.88\%. Qualitative masks in Fig.~\ref{fig:methods} illustrate how competing baselines either miss small edits or fire along unedited background textures, while Fig.~\ref{fig:examples} directly contrasts FR and SP predictions on identical edited foregrounds.
  \begin{table*}[!tb]\centering\RCTableStyle
  \caption{Zero-shot localization on public image pairs (\%). IoU is reported at the calibrated threshold and at 0.5. FPR uses the calibrated threshold.}\label{tab:public}%
  \RCFitWidth{\textwidth}{\setlength{\tabcolsep}{2.5pt}%
\begin{tabularx}{\textwidth}{l*{12}{Y}}
\toprule
\rowcolor{fcsblue}
 & \multicolumn{4}{c}{\FCSTH{Native}} & \multicolumn{4}{c}{\FCSTH{Affine}} & \multicolumn{4}{c}{\FCSTH{Gaussian + JPEG}} \\
\arrayrulecolor{white}\cline{2-13}\arrayrulecolor{fcsblue}
\rowcolor{fcsblue}
\RCTwoRowHeaderBot{Method} & \FCSTH{IoU$_{\mathrm{cal}}\uparrow$} & \FCSTH{IoU$_{0.5}\uparrow$} & \FCSTH{FPR$\downarrow$} & \FCSTH{AP$\uparrow$} & \FCSTH{IoU$_{\mathrm{cal}}\uparrow$} & \FCSTH{IoU$_{0.5}\uparrow$} & \FCSTH{FPR$\downarrow$} & \FCSTH{AP$\uparrow$} & \FCSTH{IoU$_{\mathrm{cal}}\uparrow$} & \FCSTH{IoU$_{0.5}\uparrow$} & \FCSTH{FPR$\downarrow$} & \FCSTH{AP$\uparrow$} \\
\rowcolor{fcstblsub}
\multicolumn{13}{c}{\emph{CoCoGlide (507 pairs)}} \\
SIGMA & 87.59 & 92.34 & \textbf{0.41} & 99.19 & 84.35 & 86.89 & \textbf{0.90} & 97.39 & 85.88 & 81.88 & \textbf{1.20} & 97.71 \\
\rowcolor{fcstblalt}
Same-input control & \underline{95.05} & \underline{95.71} & 1.46 & \textbf{99.70} & \underline{92.06} & \underline{92.87} & 3.69 & \underline{98.54} & \underline{88.90} & \underline{90.49} & 2.39 & \underline{98.67} \\
Aligned DASS & 85.58 & 85.17 & \underline{1.42} & 98.36 & 82.74 & 82.31 & \underline{1.66} & 97.06 & 82.00 & 82.25 & \underline{2.04} & 97.45 \\
\rowcolor{fcstblalt}
Ours & \textbf{95.26} & \textbf{95.78} & \underline{1.42} & \textbf{99.70} & \textbf{92.64} & \textbf{93.25} & 3.33 & \textbf{98.60} & \textbf{89.80} & \textbf{91.07} & 2.18 & \textbf{98.80} \\
\rowcolor{fcstblsub}
\multicolumn{13}{c}{\emph{MagicBrush (535 pairs)}} \\
SIGMA & 79.62 & 83.46 & \textbf{0.37} & 96.88 & 69.89 & 73.56 & \textbf{0.44} & 92.34 & 64.80 & 60.50 & \underline{1.63} & 86.15 \\
\rowcolor{fcstblalt}
Same-input control & \underline{87.59} & \textbf{88.94} & 1.68 & 97.91 & \underline{86.90} & \textbf{88.54} & 1.88 & 97.35 & 82.58 & 85.88 & 2.06 & 97.14 \\
Aligned DASS & 86.68 & 87.84 & \underline{1.47} & \textbf{98.91} & 85.69 & 86.94 & \underline{1.48} & \textbf{97.96} & \textbf{85.92} & \textbf{86.98} & \textbf{1.47} & \textbf{98.38} \\
\rowcolor{fcstblalt}
Ours & \textbf{87.82} & \underline{88.80} & 1.65 & \underline{98.23} & \textbf{87.17} & \underline{88.40} & 1.82 & \underline{97.48} & \underline{84.05} & \underline{86.41} & 1.77 & \underline{97.24} \\
\bottomrule
\end{tabularx}
}%
  \end{table*}

\subsubsection{Zero-shot transfer to public editing benchmarks}
\RCFigureW[!t]{examples}{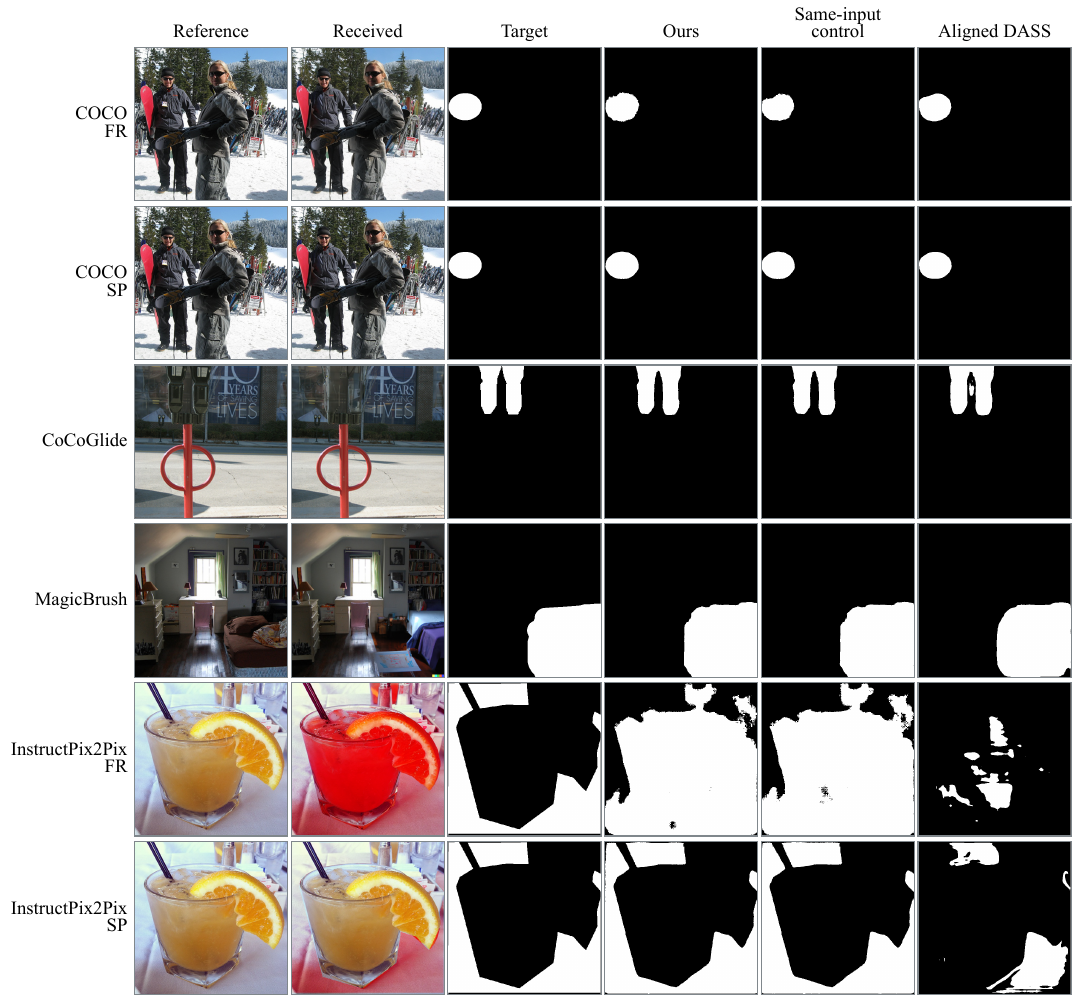}{0.76}{Qualitative localization on matched full outputs (FR) and local splices (SP), together with zero-shot public image pairs. White denotes the ground-truth or predicted edit mask using each model's frozen calibrated threshold. In the InstructPix2Pix example, instructing the editor to turn the table bright red also shifts the drink color outside the annotated target, whereas SP restores the reference background outside the target.}
We evaluate the four models on 507 CoCoGlide pairs~\cite{guillaro2023trufor} and all 535 first-turn pairs in the MagicBrush test split~\cite{zhang2023magicbrush}, keeping model weights and decision thresholds fixed. We exclude five CoCoGlide pairs whose source images also appear in our training set. CoCoGlide is evaluated against its official clean reference crops, MagicBrush targets are extracted from the mask alpha channel, and reference reconstruction uses the same fixed Stable Diffusion 2 autoencoder across all editors.

Under the frozen calibrated thresholds (Table~\ref{tab:public}), ReferenceContrast reaches 95.26\% IoU on original CoCoGlide pairs (with AP reaching 99.70\%) and outperforms Aligned DASS by 7.80 to 9.90 percentage points across the three CoCoGlide conditions. On MagicBrush, ReferenceContrast leads on native (87.82\%) and affinely perturbed (87.17\%) pairs, whereas Aligned DASS leads by 1.86 percentage points after Gaussian blur and JPEG compression, and SIGMA trades substantially lower IoU for the lowest background FPR in five of the six settings. Relative to the Same-input control, explicit background compensation improves calibrated IoU across all six public conditions by 0.22 to 1.47 percentage points, and the 95\% intervals were above zero, while the control holds a slight edge at threshold 0.5 on native and affine MagicBrush pairs.

\RCFigureW[!b]{evidence}{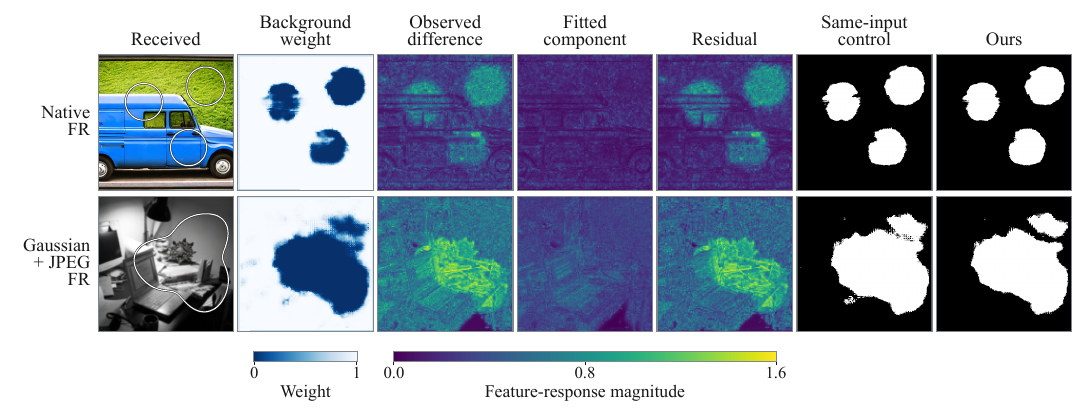}{0.86}{Visualization of local background fitting on native (top) and blur--JPEG processed (bottom) full outputs. The outline marks the ground-truth target. The observed difference $d$, fitted background component $Bc^\ast$, and residual $e=d-Bc^\ast$ are plotted on a shared root-mean-square feature-amplitude scale.}
\subsubsection{Robustness and cross-editor transfer}
Table~\ref{tab:transfer} examines robustness to geometric misalignment, query post-processing, and unseen generative editors at frozen calibrated thresholds. Under native and affine conditions, ReferenceContrast leads all three models on FR (88.65\% and 87.29\%, respectively). When stronger background perturbations are introduced, the gain from explicit background compensation over the Same-input control widens markedly: ReferenceContrast improves FR IoU by 2.90 percentage points under local warping (77.93\% vs.\ 75.03\%) and by 2.74 points after Gaussian blur and JPEG compression (82.46\% vs.\ 79.72\%). Under both severe degradations, however, Aligned DASS achieves higher absolute overlap (84.97\% and 86.50\% FR IoU).
  \begin{table}[!htb]\centering\RCTableStyle
  \caption{Full-output and splice IoU (\%) at frozen calibrated thresholds. Each condition contains 120 sources and 360 targets.}\label{tab:transfer}%
  \RCFitWidth{\columnwidth}{\setlength{\tabcolsep}{2.5pt}%
\begin{tabularx}{\columnwidth}{l*{6}{Y}}
\toprule
\rowcolor{fcsblue}
 & \multicolumn{2}{c}{\FCSTH{Ours}} & \multicolumn{2}{c}{\FCSTH{Same-input}} & \multicolumn{2}{c}{\FCSTH{Aligned DASS}} \\
\arrayrulecolor{white}\cline{2-7}\arrayrulecolor{fcsblue}
\rowcolor{fcsblue}
\RCTwoRowHeaderBot{Condition} & \FCSTH{FR} & \FCSTH{SP} & \FCSTH{FR} & \FCSTH{SP} & \FCSTH{FR} & \FCSTH{SP} \\
\rowcolor{fcstblsub}
\multicolumn{7}{c}{\emph{Reference perturbation or query processing}} \\
Native & \textbf{88.65} & \underline{96.69} & \underline{87.67} & 96.55 & 87.15 & \textbf{97.50} \\
\rowcolor{fcstblalt}
Affine & \textbf{87.29} & \underline{95.15} & 85.41 & 94.87 & \underline{86.74} & \textbf{95.32} \\
Local warp & \underline{77.93} & \underline{86.62} & 75.03 & 84.66 & \textbf{84.97} & \textbf{94.42} \\
\rowcolor{fcstblalt}
Gaussian + JPEG & \underline{82.46} & \underline{86.06} & 79.72 & 84.76 & \textbf{86.50} & \textbf{91.99} \\
\rowcolor{fcstblsub}
\multicolumn{7}{c}{\emph{Transfer across editors}} \\
SD 1.5 & \textbf{87.47} & \underline{96.64} & 87.38 & 96.46 & \underline{87.42} & \textbf{97.54} \\
\rowcolor{fcstblalt}
SDXL & \underline{90.88} & \underline{95.96} & \textbf{91.21} & 95.76 & 89.54 & \textbf{97.25} \\
InstructPix2Pix & \underline{17.41} & \textbf{93.17} & \textbf{17.65} & \underline{92.99} & 13.73 & 68.95 \\
\bottomrule
\end{tabularx}
}%
  \end{table}

On Stable Diffusion 1.5 full outputs, the three models obtain similar IoU scores (87.38--87.47\%), while on SDXL full outputs ReferenceContrast reaches 90.88\% FR IoU versus 91.21\% for the Same-input control and 89.54\% for Aligned DASS. InstructPix2Pix reveals a qualitatively different challenge: because it operates without an explicit spatial mask, editing instructions frequently induce color or lighting shifts outside the annotated object, such as altering the color of the drink when asked to edit the table in Fig.~\ref{fig:examples}. Restoring the reference background raises ReferenceContrast's IoU from 17.41\% to 93.17\% and lowers its background FPR from 44.88\% to 0.66\%. On the same splices, the same-input control and Aligned DASS reach 92.99\% and 68.95\% IoU, respectively.

\RCFigureW[!t]{effects}{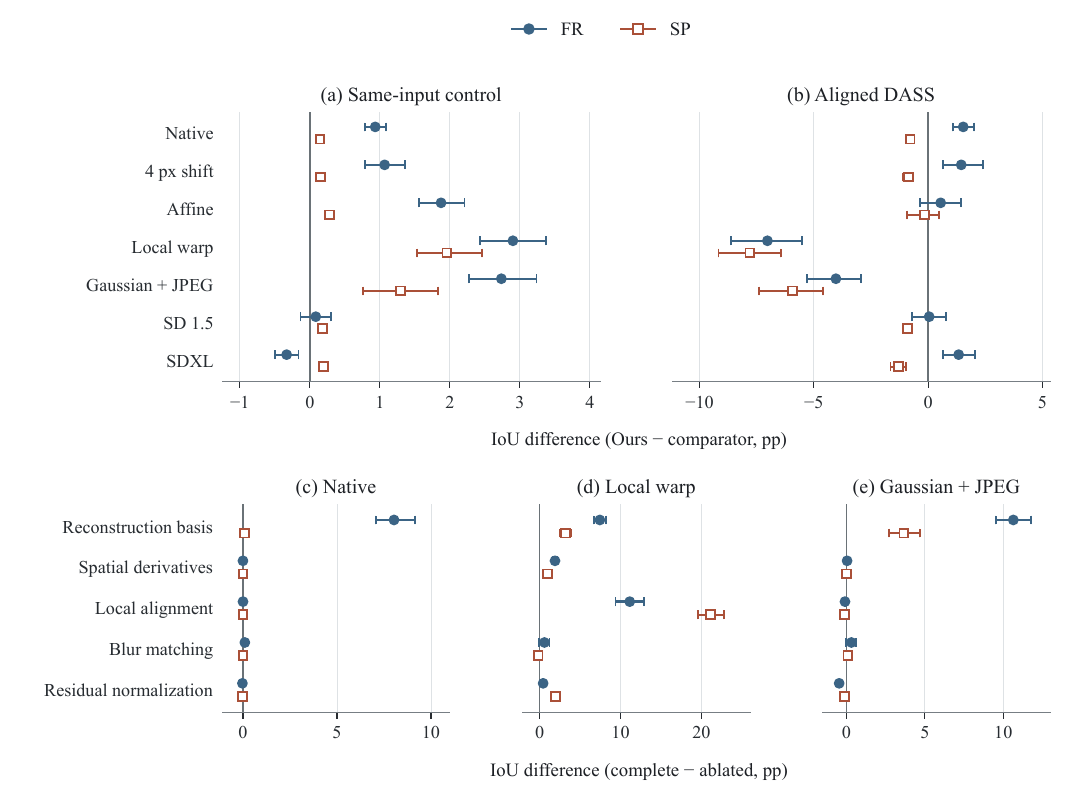}{0.73}{Paired IoU differences with pointwise 95\% bootstrap confidence intervals. Panels (a,b) compare models on 600 native sources and 120 sources per remaining condition. Panels (c--e) ablate one component at a time at inference on the matched 120-source subset while holding weights and thresholds fixed.}
\begin{table*}[!b]\centering\RCTableStyle
\caption{Independent confirmation on 120 new sources at frozen calibrated thresholds. $\Delta$IoU is the paired gain over the same-input control in percentage points.}\label{tab:confirmation}
\begin{tabularx}{\textwidth}{l*{5}{Y}}
\toprule
\rowcolor{fcstblsub}
\multicolumn{6}{c}{\emph{(a) Edit localization (IoU, \%)}} \\
\rowcolor{fcsblue}
\FCSTH{Condition} & \FCSTH{Output} & \FCSTH{Ours} & \FCSTH{Same-input control} & \FCSTH{Aligned DASS} & \FCSTH{$\Delta$IoU [95\% CI]} \\
Native & FR & \textbf{87.81} & 86.74 & \underline{86.94} & +1.07 [0.71, 1.45] \\
\rowcolor{fcstblalt}
 & SP & \underline{96.84} & 96.70 & \textbf{97.56} & +0.14 [0.13, 0.16] \\
Local warp & FR & \underline{74.86} & 71.93 & \textbf{84.29} & +2.93 [2.49, 3.36] \\
\rowcolor{fcstblalt}
 & SP & \underline{84.40} & 82.58 & \textbf{94.15} & +1.83 [1.52, 2.16] \\
Gaussian + JPEG & FR & \underline{82.15} & 78.81 & \textbf{85.68} & +3.34 [2.75, 3.98] \\
\rowcolor{fcstblalt}
 & SP & \underline{86.22} & 84.53 & \textbf{91.46} & +1.69 [1.14, 2.30] \\
\bottomrule
\end{tabularx}
\par\vspace{6pt}
\begin{tabularx}{\textwidth}{l*{3}{Y}}
\toprule
\rowcolor{fcstblsub}
\multicolumn{4}{c}{\emph{(b) False-positive rate on unedited images (\%)}} \\
\rowcolor{fcsblue}
\FCSTH{Condition} & \FCSTH{Ours} & \FCSTH{Same-input control} & \FCSTH{Aligned DASS} \\
Original & \textbf{0.00} & \textbf{0.00} & \textbf{0.00} \\
\rowcolor{fcstblalt}
Reconstruction & \textbf{0.00} & \underline{$<$0.01} & 0.02 \\
Local warp & \underline{2.65} & 3.06 & \textbf{0.10} \\
\rowcolor{fcstblalt}
Gaussian + JPEG & \underline{0.74} & 1.21 & \textbf{0.10} \\
\bottomrule
\end{tabularx}

\end{table*}
\subsection{Ablation studies and sensitivity analysis}
\subsubsection{Visualizing local background fitting}
Figure~\ref{fig:evidence} visualizes the intermediate feature fields produced by the bounded local fit on native and blur--JPEG degraded full outputs. The fitted component captures part of the structured background response, while some texture remains in the residual, which the second pass reads alongside the original image-pair features.

\subsubsection{Inference-time component ablations}
In Fig.~\ref{fig:effects}, the top row (panels a and b) compares ReferenceContrast against the two matched comparators across conditions, whereas the bottom row (panels c--e) performs frozen inference-time interventions that remove one operation at a time while holding the trained weights and calibrated threshold fixed. Omitting the autoencoder reconstruction basis direction causes the largest drop on native full outputs, reducing FR IoU by 8.03 percentage points. Under local warping, disabling the gated FFD alignment costs 11.13 points on FR and 21.13 points on SP, confirming its central role in mitigating nonrigid misalignment, whereas removing gradient-aware residual normalization reduces warped SP IoU by 2.01 points with little change on native SP. The spatial derivatives also help under local warping, where removing them reduces FR IoU by 1.90 percentage points. Under Gaussian blur followed by JPEG compression, omitting blur matching has little effect on IoU, with the 95\% confidence intervals spanning zero for both FR and SP.Removing the spatial derivatives also reduces FR IoU by 1.90 percentage points under local warping. The effect of blur matching is smaller under Gaussian blur followed by JPEG compression, with the paired 95\% confidence intervals including zero for both FR and SP.

\RCFigureW[!t]{geometry}{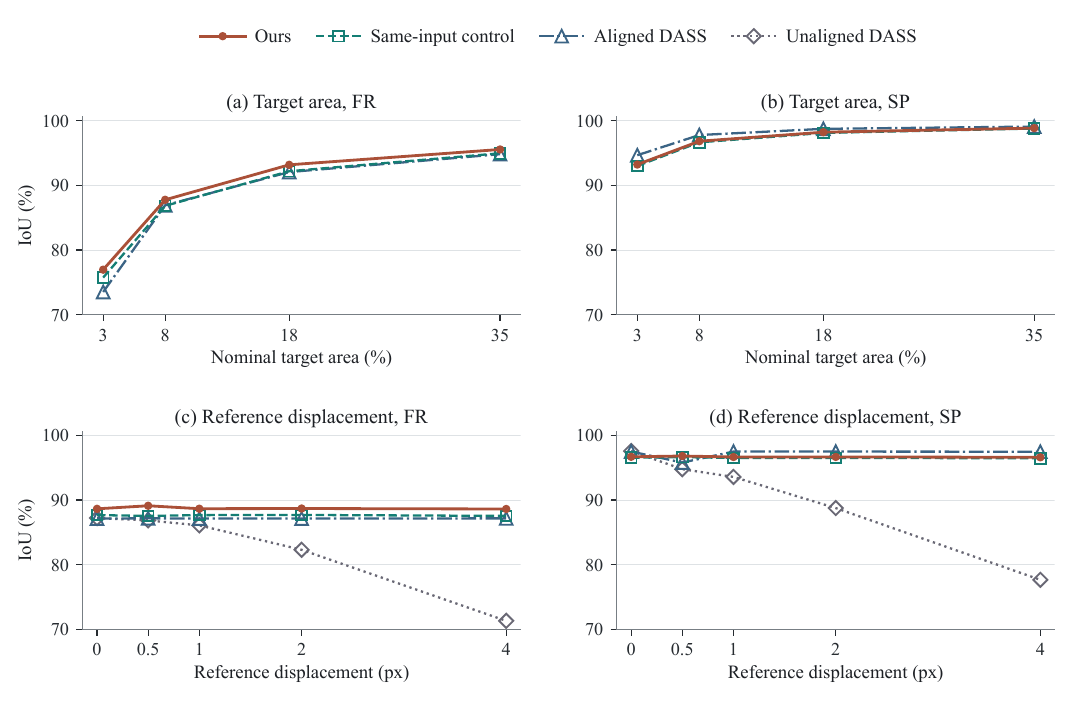}{0.78}{Sensitivity of localization IoU to nominal target area (450 cases per level) and pure reference translation (the same 120 sources across all shifts). Both DASS displacement curves use identical model weights.}
\subsubsection{Sensitivity to target area and reference displacement}
Figure~\ref{fig:geometry} reports localization sensitivity across target sizes and pure reference translations. Performance improves steadily with target area, with the largest gains on full outputs where small edits are easiest to confuse with background drift. At the smallest target level (3\% image area), ReferenceContrast reaches 76.97\% FR IoU versus 73.52\% for Aligned DASS, whereas on the corresponding splices Aligned DASS leads (94.66\% vs.\ 93.22\%). Under a 4-pixel reference shift, unaligned DASS drops to 71.33\% FR IoU, whereas enabling our reference correction lifts DASS to 87.17\% (both DASS curves use the same weights and decision threshold), and ReferenceContrast reaches 88.62\%.

\subsection{Independent testing, stability, and efficiency}
\subsubsection{Evaluation on independent sources}
We evaluated the frozen models on 120 newly sampled sources (40 per domain, 360 targets) following the same generation protocol. As shown in Table~\ref{tab:confirmation}(a), the FR gains over the Same-input control persisted on the new sources: +1.07 percentage points on native FR, +2.93 points under local warping, and +3.34 points after Gaussian blur and JPEG compression, and the 95\% intervals were above zero. Aligned DASS again leads in absolute IoU under local warping and blur--JPEG. ReferenceContrast produced no false-positive pixels on the original or reconstructed images in this set. Local warping increased the false-positive rate for all three models (Table~\ref{tab:confirmation}(b)).

\subsubsection{Stability across training seeds}
  \begin{table}[!htb]\centering\RCTableStyle
  \caption{IoU gain over the same-input control on the test set (mean (sample SD), in percentage points, over three continuation seeds).}\label{tab:stability}%
  \RCFitWidth{\columnwidth}{\setlength{\tabcolsep}{2pt}%
\begin{tabularx}{\columnwidth}{l*{3}{Y}c}
\toprule
\rowcolor{fcsblue}
 & \multicolumn{2}{c}{\FCSTH{Calibrated threshold}} & \multicolumn{2}{c}{\FCSTH{Threshold 0.5}} \\
\arrayrulecolor{white}\cline{2-5}\arrayrulecolor{fcsblue}
\rowcolor{fcsblue}
\RCTwoRowHeaderBot{Condition} & \FCSTH{FR} & \FCSTH{SP} & \FCSTH{FR} & \FCSTH{SP} \\
Native & 0.89 (0.04) & 0.10 (0.04) & 1.75 (0.18) & $-$0.01 ($<$0.01) \\
\rowcolor{fcstblalt}
Affine & 1.79 (0.07) & 0.26 (0.02) & 2.17 (0.21) & 0.32 (0.01) \\
Local warp & 2.91 (0.02) & 1.79 (0.14) & 2.14 (0.01) & 1.49 (0.04) \\
\rowcolor{fcstblalt}
Gaussian + JPEG & 2.98 (0.21) & 1.32 (0.03) & 1.54 (0.15) & 1.16 (0.10) \\
\bottomrule
\end{tabularx}
}%
  \end{table}
Across three paired continuation runs from the same initialization (Table~\ref{tab:stability}), the FR gain over the Same-input control was positive under all four conditions at the calibrated threshold, reaching 2.98 (0.21) percentage points under blur and JPEG compression, while native SP differences remained near zero under both operating points.

\subsubsection{Parameter count and inference time}
Table~\ref{tab:efficiency} compares online parameter counts and inference latency per $512\times512$ image pair on a single NVIDIA RTX 4090 GPU, counting the shared registration encoder once and excluding offline image loading and reference reconstruction. ReferenceContrast uses 0.33 million online parameters (including the shared frozen encoder), compared with 130.43 million for Aligned DASS, and achieves a median latency of 109.7~ms (P90: 111.0~ms), adding about 13~ms over the Same-input control (96.7~ms) while remaining faster than Aligned DASS (121.9~ms median, 127.7~ms P90).
  \begin{table}[!htb]\centering\RCTableStyle
  \caption{Online inference per $512\times512$ image pair on one RTX 4090.}\label{tab:efficiency}%
  \RCFitWidth{\columnwidth}{\begin{tabularx}{\columnwidth}{l*{3}{Y}}
\toprule
\rowcolor{fcsblue}
\FCSTH{Method} & \FCSTH{Params (M)} & \FCSTH{Median (ms)} & \FCSTH{P90 (ms)} \\
Ours & \textbf{0.33} & \underline{109.7} & \underline{111.0} \\
\rowcolor{fcstblalt}
Same-input control & \textbf{0.33} & \textbf{96.7} & \textbf{100.4} \\
Aligned DASS & 130.43 & 121.9 & 127.7 \\
\bottomrule
\end{tabularx}
}%
  \end{table}

\section{Discussion}
\label{sec:discussion}

Restoring the reference background improves localization in the paired FR and SP outputs. On full outputs, explicit background compensation yields larger IoU gains over the same-input control under local warping and Gaussian blur followed by JPEG compression than on native pairs, and these gains persisted on independent confirmation sources and repeated continuation seeds using 0.33 million online parameters (including the shared frozen encoder). The gains over the same-input control also persisted on both public benchmarks at the calibrated thresholds.

Three limitations of the current method also stand out. First, ReferenceContrast assumes that the archived reference depicts the same underlying scene and that geometric misalignment stays within the capture range of our affine and gated FFD registration; severe cropping, large occlusions, or nonrigid deformations beyond that range can leave structured differences in unedited regions that first-order spatial derivatives cannot linearize. Second, as seen on the InstructPix2Pix transfer panel, unmasked instruction-guided editors often alter colors, lighting, or textures well outside the annotated target object; when the editor changes pixels outside the annotated target, image-pair comparison alone cannot separate unintended editor leakage from user-intended edits without semantic or prompt-level context. Third, the two matched architectures lead under different regimes: ReferenceContrast achieves higher IoU than Aligned DASS on native full-output pairs and zero-shot CoCoGlide, whereas Aligned DASS retains higher absolute IoU under severe local warping and strong blur--JPEG degradation.

\section{Conclusion}
\label{sec:conclusion}

ReferenceContrast is a reference-based localization framework for generative image edits that models benign background variation directly from the archived source. By combining multi-stage affine, spectral blur, and gated local alignment with a ring-supported, box-constrained local regression over four reference-derived response directions (autoencoder reconstruction, Gaussian smoothing, and spatial feature derivatives), and fusing the edge-normalized residual with raw image-pair features in a shared two-pass readout, the framework separates explainable background drift from genuine edits without requiring watermarks or editing prompts.

Across 600 test sources spanning natural and synthetic domains, ReferenceContrast achieves the highest native full-output IoU among ten evaluated methods (89.27\% overall at threshold 0.5) at 109.7~ms median latency. At the frozen calibrated thresholds, ReferenceContrast improves IoU over the same-input control in all six public benchmark conditions. Its gains under local warping and blur followed by JPEG compression also persist on the independent confirmation set. Future work will extend the local response basis to capture spatially varying photometric shifts and incorporate lightweight multi-scale context for severe nonrigid distortions.

\fontsize{8.5pt}{10pt}\selectfont

\section*{Acknowledgements}
The authors thank the maintainers of the public benchmark datasets (COCO, Open Images, CoCoGlide, and MagicBrush) used in this study.

\section*{Competing interests}
The authors declare that they have no competing interests or financial conflicts to disclose.

\bibliographystyle{preprint}
\bibliography{source/references}

@inproceedings{rombach2022ldm,
  author    = {Rombach, Robin and Blattmann, Andreas and Lorenz, Dominik and Esser, Patrick and Ommer, Bj{\"o}rn},
  title     = {High-Resolution Image Synthesis With Latent Diffusion Models},
  booktitle = {Proceedings of the IEEE/CVF Conference on Computer Vision and Pattern Recognition},
  year      = {2022},
  pages     = {10684--10695}
}

@article{simeoni2025dinov3,
  author  = {Sim{\'e}oni, Oriane and Vo, Huy V. and Seitzer, Maximilian and Baldassarre, Federico and Oquab, Maxime and Jose, Cijo and Khalidov, Vasil and Szafraniec, Marc and Yi, Seungeun and Ramamonjisoa, Micha{\"e}l and Massa, Francisco and Haziza, Daniel and Wehrstedt, Luca and Wang, Jianyuan and Darcet, Timoth{\'e}e and Moutakanni, Th{\'e}o and Sentana, Leonel and Roberts, Claire and Vedaldi, Andrea and Tolan, Jamie and Brandt, John and Couprie, Camille and Mairal, Julien and J{\'e}gou, Herv{\'e} and Labatut, Patrick and Bojanowski, Piotr},
  title   = {{DINOv3}},
  journal = {Transactions on Machine Learning Research},
  year    = {2026}
}

@inproceedings{qu2024caaa,
  author    = {Qu, Chenfan and Zhong, Yiwu and Liu, Chongyu and Xu, Guitao and Peng, Dezhi and Guo, Fengjun and Jin, Lianwen},
  title     = {Towards Modern Image Manipulation Localization: A Large-Scale Dataset and Novel Methods},
  booktitle = {Proceedings of the IEEE/CVF Conference on Computer Vision and Pattern Recognition},
  year      = {2024},
  pages     = {10781--10790}
}

@inproceedings{ricker2024aeroblade,
  author    = {Ricker, Jonas and Lukovnikov, Denis and Fischer, Asja},
  title     = {{AEROBLADE}: Training-Free Detection of Latent Diffusion Images Using Autoencoder Reconstruction Error},
  booktitle = {Proceedings of the IEEE/CVF Conference on Computer Vision and Pattern Recognition},
  year      = {2024},
  pages     = {9130--9140}
}

@inproceedings{zheng2024anychange,
  author    = {Zheng, Zhuo and Zhong, Yanfei and Zhang, Liangpei and Ermon, Stefano},
  title     = {Segment Any Change},
  booktitle = {Advances in Neural Information Processing Systems},
  volume    = {37},
  year      = {2024},
  pages     = {81204--81224}
}

@inproceedings{kim2025gescf,
  author    = {Kim, Jae-Woo and Kim, Ue-Hwan},
  title     = {Towards Generalizable Scene Change Detection},
  booktitle = {Proceedings of the IEEE/CVF Conference on Computer Vision and Pattern Recognition},
  year      = {2025},
  pages     = {24463--24473}
}

@inproceedings{lin2025rscd,
  author    = {Lin, Chun-Jung and Garg, Sourav and Chin, Tat-Jun and Dayoub, Feras},
  title     = {Robust Scene Change Detection Using Visual Foundation Models and Cross-Attention Mechanisms},
  booktitle = {Proceedings of the IEEE International Conference on Robotics and Automation},
  year      = {2025},
  pages     = {8337--8343}
}

@inproceedings{liu2026geoscd,
  author    = {Liu, Ziling and Chen, Ziwei and Gao, Mingqi and Yang, Jinyu and Zheng, Feng},
  title     = {Leveraging Geometric Priors for Unaligned Scene Change Detection},
  booktitle = {Proceedings of the IEEE International Conference on Robotics and Automation},
  year      = {2026},
  pages     = {20773--20780},
  doi       = {10.1109/ICRA57385.2026.11696778}
}

@inproceedings{yeh2026fastgescf,
  author    = {Yeh, Yi-Heng and Huang, Chuan-Yuan and Chen, Kuan-Wen and Lu, Li-Yu},
  title     = {Towards Practical Scene Change Detection: A Fast, Unaligned Video Framework via Spatiotemporal Alignment},
  booktitle = {Proceedings of the IEEE/RSJ International Conference on Intelligent Robots and Systems},
  year      = {2026},
  pages     = {10376--10383},
  doi       = {10.1109/IROS61738.2026.11776810}
}

@inproceedings{lin2014coco,
  author    = {Lin, Tsung-Yi and Maire, Michael and Belongie, Serge and Hays, James and Perona, Pietro and Ramanan, Deva and Doll{\'a}r, Piotr and Zitnick, C. Lawrence},
  title     = {{Microsoft COCO}: Common Objects in Context},
  booktitle = {Proceedings of the European Conference on Computer Vision},
  year      = {2014},
  pages     = {740--755}
}

@inproceedings{zhang2025omniguard,
  author    = {Zhang, Xuanyu and Tang, Zecheng and Xu, Zhipei and Li, Runyi and Xu, Youmin and Chen, Bin and Gao, Feng and Zhang, Jian},
  title     = {{OmniGuard}: Hybrid Manipulation Localization via Augmented Versatile Deep Image Watermarking},
  booktitle = {Proceedings of the IEEE/CVF Conference on Computer Vision and Pattern Recognition},
  year      = {2025},
  pages     = {3008--3018}
}

@inproceedings{yang2025stableguard,
  author    = {Yang, Haoxin and Liu, Bangzhen and Xu, Xuemiao and Xu, Cheng and Yu, Yuyang and Huang, Zikai and Wang, Yi and He, Shengfeng},
  title     = {{StableGuard}: Towards Unified Copyright Protection and Tamper Localization in Latent Diffusion Models},
  booktitle = {Advances in Neural Information Processing Systems},
  volume    = {38},
  year      = {2025},
  pages     = {16462--16490}
}

@inproceedings{zhuang2026sigma,
  author    = {Zhuang, Peiyu and Yang, Jianquan and Li, Haodong and Cai, Zhuoying and Xie, Ruitao and Zeng, Jishen and Chen, Baoying and Huang, Jiwu and Cao, Xiaochun},
  title     = {{SIGMA}: Semantic-Difference Instruction-Grounding Mask Annotator for Text-Driven Image Manipulation Localization},
  booktitle = {Advances in Neural Information Processing Systems},
  year      = {2026},
  note      = {arXiv:2605.27924}
}

@inproceedings{black2021comparator,
  author    = {Black, Alexander and Bui, Tu and Jin, Hailin and Swaminathan, Vishy and Collomosse, John},
  title     = {Deep Image Comparator: Learning to Visualize Editorial Change},
  booktitle = {Proceedings of the IEEE/CVF Conference on Computer Vision and Pattern Recognition Workshops},
  year      = {2021},
  pages     = {972--980}
}

@misc{black2022simprov,
  author = {Black, Alexander and Bui, Tu and Jenni, Simon and Zhang, Zhifei and Swaminathan, Viswanathan and Collomosse, John},
  title  = {{SImProv}: Scalable Image Provenance Framework for Robust Content Attribution},
  year   = {2022},
  note   = {arXiv preprint arXiv:2206.14245}
}

@article{mi2026ugdiml,
  author  = {Mi, Yachun and He, Xingyang and Sun, Shixin and Li, Yu and Li, Zhixuan and Jin, Jian and Hui, Chen and Liu, Shaohui},
  title   = {{UGD-IML}: A Unified Generative Diffusion-Based Framework for Constrained and Unconstrained Image Manipulation Localization},
  journal = {Neurocomputing},
  volume  = {696},
  pages   = {134064},
  year    = {2026}
}

@inproceedings{brooks2023instructpix2pix,
  author    = {Brooks, Tim and Holynski, Aleksander and Efros, Alexei A.},
  title     = {{InstructPix2Pix}: Learning to Follow Image Editing Instructions},
  booktitle = {Proceedings of the IEEE/CVF Conference on Computer Vision and Pattern Recognition},
  year      = {2023},
  pages     = {18392--18402}
}

@article{kuznetsova2020openimages,
  author  = {Kuznetsova, Alina and Rom, Hassan and Alldrin, Neil and Uijlings, Jasper and Krasin, Ivan and Pont-Tuset, Jordi and Kamali, Shahab and Popov, Stefan and Malloci, Matteo and Kolesnikov, Alexander and Duerig, Tom and Ferrari, Vittorio},
  title   = {The {Open Images Dataset V4}: Unified Image Classification, Object Detection, and Visual Relationship Detection at Scale},
  journal = {International Journal of Computer Vision},
  volume  = {128},
  number  = {7},
  pages   = {1956--1981},
  year    = {2020}
}

@inproceedings{zhu2026pal,
  author    = {Zhu, Xuekang and Feng, Kaiwen and Wang, Ruifeng and Wang, Xiwen and Ma, Xiaochen and Du, Bo and Jiang, Changjiang and Qu, Chenfan and Ye, Songyu and Du, Xia and Feng, Wentao and Liu, Jian and Zhou, Ji-Zhe},
  title     = {Can We Model the Artifacts Explicitly? Disentangle Artifacts via Pairwise Edit Relations for Image Manipulation Localization},
  booktitle = {Advances in Neural Information Processing Systems},
  year      = {2026},
  note      = {arXiv:2610.07916}
}

@inproceedings{simard1991tangentprop,
  author    = {Simard, Patrice and Victorri, Bernard and LeCun, Yann and Denker, John},
  title     = {{Tangent Prop}---A Formalism for Specifying Selected Invariances in an Adaptive Network},
  booktitle = {Advances in Neural Information Processing Systems},
  volume    = {4},
  pages     = {895--903},
  year      = {1991}
}

@inproceedings{liu2022convnext,
  author    = {Liu, Zhuang and Mao, Hanzi and Wu, Chao-Yuan and Feichtenhofer, Christoph and Darrell, Trevor and Xie, Saining},
  title     = {A {ConvNet} for the 2020s},
  booktitle = {Proceedings of the IEEE/CVF Conference on Computer Vision and Pattern Recognition},
  year      = {2022},
  pages     = {11976--11986}
}

@inproceedings{guillaro2023trufor,
  author    = {Guillaro, Fabrizio and Cozzolino, Davide and Sud, Avneesh and Dufour, Nicholas and Verdoliva, Luisa},
  title     = {{TruFor}: Leveraging All-Round Clues for Trustworthy Image Forgery Detection and Localization},
  booktitle = {Proceedings of the IEEE/CVF Conference on Computer Vision and Pattern Recognition},
  year      = {2023},
  pages     = {20606--20615}
}

@inproceedings{baraldi2025what,
  author    = {Baraldi, Lorenzo and Bucciarelli, Davide and Betti, Federico and Cornia, Marcella and Baraldi, Lorenzo and Sebe, Nicu and Cucchiara, Rita},
  title     = {What Changed? Detecting and Evaluating Instruction-Guided Image Edits with Multimodal Large Language Models},
  booktitle = {Proceedings of the IEEE/CVF International Conference on Computer Vision},
  year      = {2025},
  pages     = {16217--16226}
}

@inproceedings{bazyleva2025xedit,
  author    = {Bazyleva, Valentina and Bonettini, Nicol\`o and Bharaj, Gaurav},
  title     = {{X-Edit}: Detecting and Localizing Edits in Images Altered by Text-Guided Diffusion Models},
  booktitle = {Proceedings of the IEEE/CVF Conference on Computer Vision and Pattern Recognition Workshops},
  year      = {2025},
  pages     = {2754--2764}
}

@inproceedings{chen2025csi,
  author    = {Chen, Yuwei and Chang, Ming-Ching and Kirchner, Mattias and Zhang, Zhenfei and Li, Xin and Basharat, Arslan and Hoogs, Anthony},
  title     = {A Semantically Impactful Image Manipulation Dataset: Characterizing Image Manipulations Using Semantic Significance},
  booktitle = {Proceedings of the IEEE/CVF Winter Conference on Applications of Computer Vision},
  year      = {2025},
  pages     = {7648--7657}
}

@inproceedings{yu2024diffforensics,
  author    = {Yu, Zeqin and Ni, Jiangqun and Lin, Yuzhen and Deng, Haoyi and Li, Bin},
  title     = {{DiffForensics}: Leveraging Diffusion Prior to Image Forgery Detection and Localization},
  booktitle = {Proceedings of the IEEE/CVF Conference on Computer Vision and Pattern Recognition},
  year      = {2024},
  pages     = {12765--12774}
}

@inproceedings{zhu2026rita,
  author    = {Zhu, Xuekang and Zhou, Ji-Zhe and Feng, Kaiwen and Qu, Chenfan and Wang, Xiwen and Wang, Yunfei and Zhou, Liting and Liu, Jian},
  title     = {Revisiting Image Manipulation Localization under Realistic Manipulation Scenarios},
  booktitle = {Findings of the IEEE/CVF Conference on Computer Vision and Pattern Recognition},
  year      = {2026},
  pages     = {7198--7207}
}

@inproceedings{wang2023editbench,
  author    = {Wang, Su and Saharia, Chitwan and Montgomery, Ceslee and Pont-Tuset, Jordi and Noy, Shai and Pellegrini, Stefano and Onoe, Yasumasa and Laszlo, Sarah and Fleet, David J. and Soricut, Radu and Baldridge, Jason and Norouzi, Mohammad and Anderson, Peter and Chan, William},
  title     = {Imagen Editor and {EditBench}: Advancing and Evaluating Text-Guided Image Inpainting},
  booktitle = {Proceedings of the IEEE/CVF Conference on Computer Vision and Pattern Recognition},
  year      = {2023},
  pages     = {18359--18369}
}

@inproceedings{chen2021mvss,
  author    = {Chen, Xinru and Dong, Chengbo and Ji, Jiaqi and Cao, Juan and Li, Xirong},
  title     = {Image Manipulation Detection by Multi-View Multi-Scale Supervision},
  booktitle = {Proceedings of the IEEE/CVF International Conference on Computer Vision},
  year      = {2021},
  pages     = {14185--14193}
}

@inproceedings{loshchilov2019adamw,
  author    = {Loshchilov, Ilya and Hutter, Frank},
  title     = {Decoupled Weight Decay Regularization},
  booktitle = {Proceedings of the International Conference on Learning Representations},
  year      = {2019}
}

@article{baker2004lucaskanade,
  author  = {Baker, Simon and Matthews, Iain},
  title   = {{Lucas--Kanade} 20 Years On: A Unifying Framework},
  journal = {International Journal of Computer Vision},
  volume  = {56},
  number  = {3},
  pages   = {221--255},
  year    = {2004}
}

@inproceedings{podell2024sdxl,
  author    = {Podell, Dustin and English, Zion and Lacey, Kyle and Blattmann, Andreas and Dockhorn, Tim and M{\"u}ller, Jonas and Penna, Joe and Rombach, Robin},
  title     = {{SDXL}: Improving Latent Diffusion Models for High-Resolution Image Synthesis},
  booktitle = {Proceedings of the 12th International Conference on Learning Representations},
  year      = {2024}
}

@inproceedings{zhang2023magicbrush,
  author    = {Zhang, Kai and Mo, Lingbo and Chen, Wenhu and Sun, Huan and Su, Yu},
  title     = {{MagicBrush}: A Manually Annotated Dataset for Instruction-Guided Image Editing},
  booktitle = {Advances in Neural Information Processing Systems},
  volume    = {36},
  pages     = {31428--31449},
  year      = {2023}
}

@article{rueckert1999ffd,
  author  = {Rueckert, Daniel and Sonoda, Luke I. and Hayes, Carmel and Hill, Derek L. G. and Leach, Martin O. and Hawkes, David J.},
  title   = {Nonrigid Registration Using Free-Form Deformations: Application to Breast {MR} Images},
  journal = {IEEE Transactions on Medical Imaging},
  volume  = {18},
  number  = {8},
  pages   = {712--721},
  year    = {1999}
}

@article{zackay2016subtraction,
  author  = {Zackay, Barak and Ofek, Eran O. and Gal-Yam, Avishay},
  title   = {Proper Image Subtraction---Optimal Transient Detection, Photometry, and Hypothesis Testing},
  journal = {The Astrophysical Journal},
  volume  = {830},
  number  = {1},
  pages   = {27},
  year    = {2016}
}

@article{liu2026crossnext,
  author  = {Liu, Yaqi and Zhang, Yifan and Xiao, Song and Yue, Wenqian and Xu, Shengwei},
  title   = {{CrossNeXt}: Interactive Siamese {ConvNeXt} with Contrastive Learning and Edge-Aware Recalibration for Constrained Image Splicing Detection and Localization},
  journal = {Expert Systems with Applications},
  volume  = {331},
  pages   = {133197},
  year    = {2026},
  doi     = {10.1016/j.eswa.2026.133197}
}

\end{document}